\documentclass[10pt,twocolumn,letterpaper]{article}
\usepackage[pagenumbers]{iccv}
\usepackage{amsthm}
\usepackage{microtype}
\usepackage{tikz}
\usetikzlibrary{arrows.meta,calc}

\theoremstyle{definition}
\newtheorem{theorem}{Theorem}
\newtheorem{proposition}{Proposition}

\newcommand{\appref}[2]{\ref{#1}}
\newcommand{\mainref}[1]{\ref{#1}}
\newcommand{\maineq}[1]{\eqref{#1}}
\newcommand{\maincite}[1]{\cite{#1}}

\definecolor{ink}{HTML}{183448}
\definecolor{sea}{HTML}{007469}
\definecolor{rust}{HTML}{B6492D}
\definecolor{cold}{HTML}{1565C0}
\definecolor{hot}{HTML}{CA2B2B}
\definecolor{mist}{HTML}{EDF4F5}
\definecolor{steel}{HTML}{516778}

\newcommand{\best}[1]{\textcolor{hot}{\textbf{#1}}}
\newcommand{\nextbest}[1]{\textcolor{cold}{#1}}
\newcommand{\E}{\mathbb{E}}

\newcommand{\F}{\mathcal{F}}
\newcommand{\norm}[1]{\lVert #1\rVert}
\newcommand{\sg}{\operatorname{sg}}
\newcommand{\ours}{Adapt-LP-X-ESQI}
\newcommand{\lead}[1]{\par\smallskip\noindent\textbf{#1.}\enspace}
\newcommand{\papertitle}{Singularity-Free Spectral Straightening for One-Step Super-Resolution}

\graphicspath{{figures/}}

\definecolor{iccvblue}{rgb}{0.21,0.49,0.74}
\usepackage[pagebackref,breaklinks,colorlinks,allcolors=iccvblue]{hyperref}
\hypersetup{pdfauthor={Hanyu Xie, Liuqian Wang},pdftitle={\papertitle}}

\title{\papertitle}
\author{%
  Hanyu Xie\textsuperscript{\textdagger}
  \qquad
  Liuqian Wang\textsuperscript{*}\\[3pt]
  China, Henan Province, Zhengzhou University%
}

\begin{document}
\maketitle
\begin{abstract}
One-step mean-flow models (MeanFlow) enable efficient image super-resolution (SR) by directly learning interval-averaged velocity fields. However, existing methods rely on frequency-agnostic linear white-noise interpolation, ignoring the stark disparity in conditional uncertainty induced by low-resolution (LR) observations across spatial frequencies. Moreover, straighter probability paths do not automatically yield well-behaved training targets and can introduce unstable velocity supervision. We find that in SR, strong LR constraints on low-frequency structure create a severe data--noise scale mismatch, causing sharp marginal probability-flow acceleration near clean data and directly amplifying the MeanFlow interval correction.

We propose \ours{}, a frequency-selective, singularity-free mean-flow training framework for one-step SR. We derive the closed-form link among conditional spectral scale, marginal acceleration, and the MeanFlow correction, and calibrate per-frequency residual scales offline via two-fold cross-fitting. Under the signal schedule $1-t$ uniquely fixed by affine transport of unknown conditional means and a white-noise endpoint, we construct the unique nonnegative noise envelope yielding linear low-frequency marginal scale evolution while preserving exact high-frequency linear flow, together with a mismatch-safe straightening range. We further prove the inevitable clean-end singularity theorem: under fixed $1-t$ and $\sigma(t)\ge t$, strictly lowering clean-end acceleration forces a diverging samplewise velocity label. Combining exact clean-domain algebraic elimination with frequency-adaptive bounded normalization removes the singular derivative in linear time, guaranteeing uniformly bounded explicit noise coefficients ($\le 1$) and exact high-frequency linear equivalence under a standard 1-NFE interface. DIV2K $\times4$ experiments confirm substantial gains in low-frequency trajectory straightness, training stability, and one-step reconstruction quality.
\end{abstract}

\section{Introduction}
\label{sec:intro}

Single-image super-resolution (SR) is a classic ill-posed inverse problem requiring both fidelity to low-resolution (LR) global structure and plausible high-frequency texture synthesis. Generative priors based on denoising diffusion~\cite{ddpm,sr3,latent} and flow matching~\cite{fm,si} markedly improve perceptual SR quality, yet iterative sampling incurs high latency. Acceleration efforts follow three main paths: (i) LR-anchored residual shifts and probability bridges such as ResShift~\cite{resshift}, I$^2$SB~\cite{i2sb}, and RFMSR~\cite{rfmsr}; (ii) multi-step teacher distillation including SinSR~\cite{sinsr}, FluxSR~\cite{fluxsr}, MFSR~\cite{mfsr}, and StrSR~\cite{strsr}; and (iii) teacher-free one-step flow maps and mean flows---MeanFlow~\cite{mean}, Improved Mean Flows (iMF)~\cite{imf}, MeanSR~\cite{meansr}, and FlowMapSR~\cite{maps}---that map pure white noise to SR outputs in one network function evaluation (1-NFE). Yet one-step mean-flow learnability hinges on underlying trajectory curvature~\cite{remeanflow}. Although reflow~\cite{rf,remeanflow} and stage-aware time sampling~\cite{meansr} partially ease curvature, existing one-step SR mean flows still adopt frequency-agnostic linear white-noise interpolation $I_t=(1-t)z_0+t\epsilon$, overlooking how unevenly LR observations constrain different frequency subspaces.

This reveals a counterintuitive mechanism: \textbf{although LR inputs tightly constrain low-frequency contours and shading while leaving high frequencies uncertain, under uniform linear white-noise interpolation it is precisely the well-constrained low-frequency subspace whose average velocity becomes harder to learn.} The reason lies in distinguishing per-sample interpolants from marginal probability-flow ODE characteristics~\cite{fm,si}. Every linear pair $(z_0,\epsilon)$ moves at constant speed, but MeanFlow learns the conditional marginal velocity $v(z_t,t,c)=\E[\dot I_t\mid I_t=z_t,c]$. Let $a_k$ be the conditional standard deviation of frequency $k$ given LR condition $c$. In low frequencies, small $a_k$ paired with unit terminal white noise causes severe \textbf{data--noise scale mismatch}: in a scalar Gaussian model, $s_0(t)=\sqrt{a_k^2(1-t)^2+t^2}$ incurs clean-end acceleration $s_0''(0)=1/a_k$. In the MeanFlow identity $u+(t-r)D_tu=v$~\cite{mean}, integration by parts gives $(t-r)D_tu=\frac{1}{t-r}\int_r^t(s-r)\ddot z_s\,ds$, so low-frequency scale mismatch directly amplifies the Jacobian--vector product (JVP) interval correction. Conversely, high frequencies carry larger conditional uncertainty and smoother marginal flows that need not be disrupted.

A restrained solution is therefore to retain pure white-noise endpoints and linear high-frequency flow while selectively straightening only low-frequency trajectories---distinct from split-network pixel-space frequency flows~\cite{frepix}, colored terminal noise priors~\cite{asasr}, or multi-round reflow~\cite{rf,remeanflow}. Realizing this in conditional SR confronts two interlocking obstacles:
\begin{itemize}[leftmargin=1.15em,itemsep=1pt,topsep=2pt]
\item \textbf{Single-pair calibration and unknown conditional means.} SR datasets offer only one HR ground truth per LR input, precluding direct multi-sample variance estimation. Unlike centered Gaussian schedules~\cite{gauss}, unknown input-dependent means uniquely lock any mean-agnostic affine signal schedule to $1-t$ (Appendix~\appref{app:mean}{A}), demanding leak-free offline residual calibration and a mismatch-safe noise envelope under fixed $1-t$ and $\sigma_k(1)=1$.
\item \textbf{Marginal straightness vs.\ velocity label singularity.} Even with exact conditional scales yielding perfectly straight marginal flows, samplewise velocity labels diverge at clean data. We prove the \textbf{inevitable clean-end singularity theorem} (\cref{th:obstruction}): under fixed $1-t$ and local noise floor $\sigma_k(t)\ge t$, strictly lowering clean-end acceleration forces $\dot\sigma_k(t)=\mathcal{O}(t^{-1/2})$ as $t\downarrow 0$, causing unbounded label second moments and explosive explicit noise coefficients. Global nonlinear time reparameterization would break high-frequency linear flows and complicate the linear-time 1-NFE interface.
\end{itemize}

To resolve both obstacles in standard linear time, we propose \textbf{\ours{}} (\cref{fig:pipeline}), uniting two-fold cross-fitted residual spectrum calibration, a selective low-frequency square-root noise envelope $\sigma_k(t)=\sqrt{t^2+2\tau_k t(1-t)}$ ($\tau_k=0$ in high frequencies), and clean-domain algebraic elimination with frequency-adaptive bounded normalization inspired by diffusion preconditioning~\cite{edm} alongside iMF diagonal tangents~\cite{imf}. Our main contributions are:
\begin{enumerate}[leftmargin=1.25em,itemsep=1pt,topsep=2pt]
\item \textbf{Scale-mismatch mechanism and clean-end singularity boundary.} We derive closed-form links among conditional scale $a_k$, marginal acceleration, and $(t-r)D_tu$, and prove \cref{th:obstruction} establishing the unavoidable $\mathcal{O}(t^{-1/2})$ samplewise label singularity under fixed $1-t$ and $\sigma_k(t)\ge t$.
\item \textbf{Residual-spectrum-guided selective straightening.} We calibrate per-frequency residual scales offline via two-fold cross-fitting and construct the unique nonnegative low-frequency noise envelope preserving white-noise priors and high-frequency linear flows without reflow, together with the mismatch-safe range $0<\tau_k<\sqrt{2}a_k$.
\item \textbf{Singularity-free linear-time regression.} We combine clean-domain elimination and frequency-adaptive normalization, prove $\kappa\ge 1$ is sufficient and necessary for uniform coefficient boundedness ($\le 1$, \cref{prop:bound}), and retain exact high-frequency linear equivalence and a standard 1-NFE interface.
\end{enumerate}

Evaluations on the full DIV2K~\cite{div2k} validation set across DiT~\cite{dit} and U-Net~\cite{unet} show that \ours{} consistently straightens low-frequency trajectories on both backbones while improving full-frequency straightness and one-step consistency on DiT; weight-matched controls attribute these gains to path geometry rather than loss reweighting. Analytic elimination suppresses clean-end noise-coefficient blow-up and markedly lowers target and gradient variance, yielding improved overall and low-frequency reconstruction fidelity as well as better perceptual quality while clarifying cross-backbone and cutoff trade-offs.

\section{Related work}
\label{sec:related}

\lead{Generative SR toward one-step restoration}
Early denoising and latent diffusion SR models~\cite{ddpm,sr3,latent} improved texture realism at the cost of dozens to hundreds of sampling steps. Subsequent acceleration evolved along three routes. First, \textbf{LR-anchored residual shifts and bridges} shorten transport via modified priors: ResShift~\cite{resshift} shifts LR--HR residuals, I$^2$SB~\cite{i2sb} and DDBM~\cite{ddbm} learn diffusion bridges, and RFMSR~\cite{rfmsr} centers flow matching on LR latents, coupling inference to non-standard priors. Second, \textbf{multi-step teacher distillation} compresses iterative priors to 1-NFE---SinSR~\cite{sinsr} distills ResShift, FluxSR~\cite{fluxsr} and FlowSR~\cite{flowsr} combine flow distillation with consistency, MFSR~\cite{mfsr} distills teachers into MeanFlow, and StrSR~\cite{strsr} adds adversarial spectral--trajectory regularization for DiT---yet requires costly teachers and risks teacher--student mismatch. Third, \textbf{teacher-free one-step flow maps and mean flows} learn self-consistent interval velocities directly from white noise: FlowMapSR~\cite{maps} compares differential and shortcut objectives, and MeanSR~\cite{meansr} introduces stage-aware time sampling. Within this teacher-free white-noise MeanFlow paradigm, we study an orthogonal question: how should intermediate noise variance be allocated across frequencies given LR conditional uncertainty?

\lead{Path straightening and mean-flow curvature}
Flow matching~\cite{fm} and stochastic interpolants~\cite{si} regress marginal ODE velocities via tractable conditional paths. Crossing sample pairs nonetheless bend marginal characteristics; Rectified Flow~\cite{rf} straightens trajectories via iterative reflow recoupling and defines integrated velocity straightness. Consistency Models~\cite{cm} enabled single-step self-consistent ODE mapping, generalized by MeanFlow~\cite{mean} to arbitrary intervals and stabilized by iMF~\cite{imf} via diagonal tangents. Recently, Re-MeanFlow~\cite{remeanflow} showed that trajectory curvature bottlenecks MeanFlow convergence and alleviated it via reflow coupling. Rather than multi-round recoupling~\cite{rf,remeanflow}, we retain independent coupling and iMF tangents~\cite{imf}, straightening conditional low-frequency ODEs in one stage via spectral scale scheduling.

\lead{Spectral scheduling, Gaussian flows, and preconditioning}
Natural images and multi-scale physical fields exhibit strong spectral anisotropy~\cite{afm}, motivating colored-noise methods (CNS~\cite{cns}, ASASR~\cite{asasr}) and frequency-heterogeneous split predictors (FREPix~\cite{frepix}), which alter terminal priors or network structure. Theoretically, Claustre~\etal~\cite{gauss} separated the variance path (governing marginal ODEs) from signal--noise factorization (governing regression variance) for centered commuting Gaussians. In conditional SR, however, unknown input-dependent means lock the affine signal coefficient to $1-t$, closing the rotational degree of freedom (Appendix~\appref{app:mean}{A}) and inducing our clean-end obstruction. Finally, inspired by diffusion preconditioning~\cite{edm}, we algebraically eliminate the singular derivative in the clean domain, apply bounded frequency-adaptive normalization, and use weight-matched controls to separate geometric straightening from loss reweighting.

\section{Preliminaries}
\label{sec:pre}

\lead{Latent conditional SR and stochastic interpolants}
Let $x$ be an HR image, $y$ its LR observation, and $\mathcal E,\mathcal D$ a frozen pretrained VAE~\cite{latent}, with $z_0=\mathcal E(x)$ and $c=\mathcal E(\operatorname{up}(y))$. Over $t\in[0,1]$, $t=0$ denotes clean data and $t=1$ independent white noise $\epsilon\sim\mathcal N(0,I)$. A conditional interpolant $I_t=\alpha(t)z_0+\sigma(t)\epsilon$~\cite{fm,si} (standard linear flow: $\alpha(t)=1-t$, $\sigma(t)=t$) induces the marginal velocity and probability-flow ODE
\begin{equation}
 v(z,t,c)=\E[\dot I_t\mid I_t=z,c],\qquad \dot z_t=v(z_t,t,c).
 \label{eq:velocity}
\end{equation}
Under standard regularity, \cref{eq:velocity} matches the conditional marginals $p_t(z\mid c)$ of $I_t$ at every $t$, yet \textbf{individual marginal characteristics $z_t$ differ from single paired interpolants $I_t$}: crossing pairs bend the conditional expectation field. Below, $z_0$ denotes a clean sample in losses and the clean endpoint of an ODE characteristic.

\lead{Average velocity and weighted acceleration integral}
For $0\le r<t\le 1$, MeanFlow~\cite{mean} learns the interval-averaged velocity $u(z_t,r,t,c)=\frac{1}{t-r}\int_r^t v(z_s,s,c)\,ds=(z_t-z_r)/(t-r)$, unifying instantaneous velocity ($r\to t$: $u=v$) and one-step sampling ($r=0,t=1$: $z_0=z_1-u(z_1,0,1,c)$). Differentiating $(t-r)u=z_t-z_r$ along characteristics gives
\begin{equation}
 u+(t-r)D_t u=v,\qquad D_tu=\partial_t u+J_z u\,v,
 \label{eq:mf}
\end{equation}
where $D_tu$ is the JVP along $(v,1)$. For absolutely continuous $v$, integration by parts expresses the interval correction as
\begin{equation}
 (t-r)D_tu=v(z_t,t,c)-u(z_t,r,t,c)=\frac{1}{t-r}\int_r^t(s-r)\,\ddot z_s\,ds.
 \label{eq:acc}
\end{equation}
Straight constant-speed paths ($\ddot z_s\equiv 0$) yield zero correction, whereas sharp acceleration---especially near $t$ where weight $s-r$ peaks---directly amplifies the JVP correction.

\lead{Diagonal tangents and unitary 2D Fourier decoupling}
Since $v$ is unobserved, flow matching regresses the unbiased samplewise velocity $V_t^{\rm pair}=\dot I_t$. To avoid high-variance JVP tangents, iMF~\cite{imf} trains $u_\theta$ jointly on the diagonal ($r=t$) and plugs $\hat v=u_\theta(I_t,t,t,c)$ into a stop-gradient JVP supervised by $V_t^{\rm pair}$; as \cref{sec:method} shows, straightening $\sigma(t)$ makes $V_t^{\rm pair}$ singular as $t\downarrow 0$. Finally, let $\F$ denote the unitary 2D-FFT over latent spatial dimensions ($Z_0=\F z_0$, $C=\F c$, $E=\F\epsilon$). By Parseval's identity ($\norm{\F z}_2=\norm{z}_2$), isotropic white noise stays i.i.d.\ standard Gaussian across Fourier coordinates, enabling frequency-selective noise schedules with unchanged $t=1$ white-noise priors and exact orthogonal straightness decomposition.

\section{Spectral trajectory straightening for conditional mean flows}
\label{sec:method}

\begin{figure*}[t]
\centering
\resizebox{\linewidth}{!}{
\begin{tikzpicture}[x=1cm,y=1cm,font=\sffamily\footnotesize,
  card/.style={rounded corners=3.5pt,fill=white,draw=steel!42,line width=.65pt,inner sep=3.4pt,align=center,minimum height=.96cm},
  core/.style={rounded corners=3.5pt,fill=sea!6,draw=sea!70,line width=.75pt,inner sep=3.4pt,align=center,minimum height=.96cm},
  infcard/.style={rounded corners=3.5pt,fill=white,draw=sea!45,line width=.65pt,inner sep=3.0pt,align=center,minimum height=.80cm},
  pill/.style={rounded corners=2.5pt,fill=ink,text=white,font=\sffamily\bfseries\scriptsize,inner xsep=5.2pt,inner ysep=2.0pt},
  seapill/.style={rounded corners=2.5pt,fill=sea,text=white,font=\sffamily\bfseries\scriptsize,inner xsep=5.2pt,inner ysep=2.0pt},
  tag/.style={rounded corners=2pt,fill=sea!12,draw=sea!40,line width=.4pt,text=sea!90!black,font=\sffamily\scriptsize,inner xsep=4.2pt,inner ysep=1.3pt},
  link/.style={-{Stealth[length=2.0mm,width=1.3mm]},line width=.8pt,draw=ink!82,rounded corners=4pt},
  spectral/.style={-{Stealth[length=2.0mm,width=1.3mm]},line width=.85pt,draw=sea,rounded corners=4pt},
  text=ink]

\fill[steel!4,rounded corners=5pt] (0,1.44) rectangle (16.80,4.68);
\draw[steel!24,rounded corners=5pt,line width=.55pt] (0,1.44) rectangle (16.80,4.68);
\fill[sea!4.5,rounded corners=5pt] (0,0) rectangle (16.80,1.24);
\draw[sea!32,rounded corners=5pt,line width=.55pt] (0,0) rectangle (16.80,1.24);

\node[pill,anchor=west] at (.20,4.39) {Training};
\node[anchor=west,font=\sffamily\scriptsize,text=steel] at (1.72,4.39) {Offline Spectral Calibration $\longrightarrow$ Selective Low-Freq Straightening $\longrightarrow$ Singularity-Free Regression};

\node[card,text width=2.28cm] (src) at (1.48,2.88) {\textbf{HR \& LR Pairs}\\[1pt]{\scriptsize Frozen VAE $\mathcal E$}};
\node[core,text width=3.55cm] (cal) at (5.52,3.62) {\textbf{1. Two-Fold Cross-Fit}\\[1pt]{\scriptsize Held-out ridge $\widehat a_k\to\tau_k$}};
\node[core,text width=3.55cm] (int) at (5.52,2.10) {\textbf{2. Spectral Sqrt Path}\\[1pt]{\scriptsize $\sigma_k(t)=\sqrt{t^2+2\tau_k t(1-t)}$}};
\node[card,text width=3.12cm] (net) at (9.92,2.10) {\textbf{Interval Velocity Net}\\[1pt]{\scriptsize $u_\theta$ \& diagonal tangent JVP}};
\node[core,text width=3.62cm] (sc)  at (14.62,3.62) {\textbf{Analytic Normalization}\\[1pt]{\scriptsize $w_u,w_\epsilon\le 1$ (high-freq $=1$)}};
\node[core,text width=3.62cm] (loss) at (14.62,2.10) {\textbf{3. Bounded Regression}\\[1pt]{\scriptsize $w_u(\mathcal U+Z_0)-w_\epsilon E$}};

\foreach \n in {cal,int,sc,loss}{
  \draw[sea,line width=2.1pt,line cap=round] ($(\n.north west)+(0.03,-0.10)$) -- ($(\n.south west)+(0.03,0.10)$);
}

\node[rounded corners=2.5pt,fill=white,draw=steel!35,line width=.5pt,text=steel,font=\sffamily\scriptsize,inner xsep=4.8pt,inner ysep=1.8pt] (cond) at (9.92,3.06) {LR latent $c$ \& interval $(r,t)$};

\draw[spectral] (src.east) -- ++(.30,0) |- (cal.west);
\draw[link]     (src.east) -- ++(.30,0) |- (int.west);
\draw[spectral] (cal.south) -- node[right,font=\sffamily\scriptsize,text=sea] {low-freq $\tau_k$} (int.north);
\draw[spectral] (cal.east) -- node[above,font=\sffamily\scriptsize,text=sea] {fixed offline $\tau_k$} node[below,font=\sffamily\scriptsize,text=steel] {with time $t$} (sc.west);
\draw[spectral] (sc.south) -- node[right,font=\sffamily\scriptsize,text=sea] {$w_u,w_\epsilon$} (loss.north);
\draw[link]     (int.east) -- node[above,font=\sffamily\scriptsize] {$I_t$} (net.west);
\draw[link]     (net.east) -- node[above,font=\sffamily\scriptsize] {$U_\theta$} node[below,font=\sffamily\scriptsize,text=steel] {$\F\!\to\!\mathcal U$} (loss.west);
\draw[link]     (cond.south) -- (net.north);

\node[seapill,anchor=west] at (.20,.84) {Inference};
\node[tag,anchor=west] at (.20,.34) {No FFT / No JVP · 1-NFE};

\node[infcard,text width=3.55cm] (eps) at (5.52,.62) {\textbf{White Noise \& Condition}\\[1pt]{\scriptsize $\epsilon\sim\mathcal N(0,I)$, LR latent $c$}};
\node[infcard,text width=3.12cm] (one) at (9.92,.62) {\textbf{Single-Step Mapping}\\[1pt]{\scriptsize $\hat z_0=\epsilon-u_\theta(\epsilon,0,1,c)$}};
\node[infcard,text width=3.62cm] (dec) at (14.62,.62) {\textbf{Decoded SR Image}\\[1pt]{\scriptsize Frozen Decoder $\hat x=\mathcal D(\hat z_0)$}};

\draw[spectral] (eps.east) -- (one.west);
\draw[spectral] (one.east) -- (dec.west);
\end{tikzpicture}}
\caption{\textbf{Training and 1-NFE inference pipeline of \ours{}.} Training forms a closed loop of offline two-fold spectral calibration, frequency-selective square-root interpolation, and singularity-free bounded regression using a shared network for diagonal tangents and interval velocities. Inference removes all FFT/JVP operations (1-NFE per latent tile). Only the flow loss is shown.}
\label{fig:pipeline}
\end{figure*}
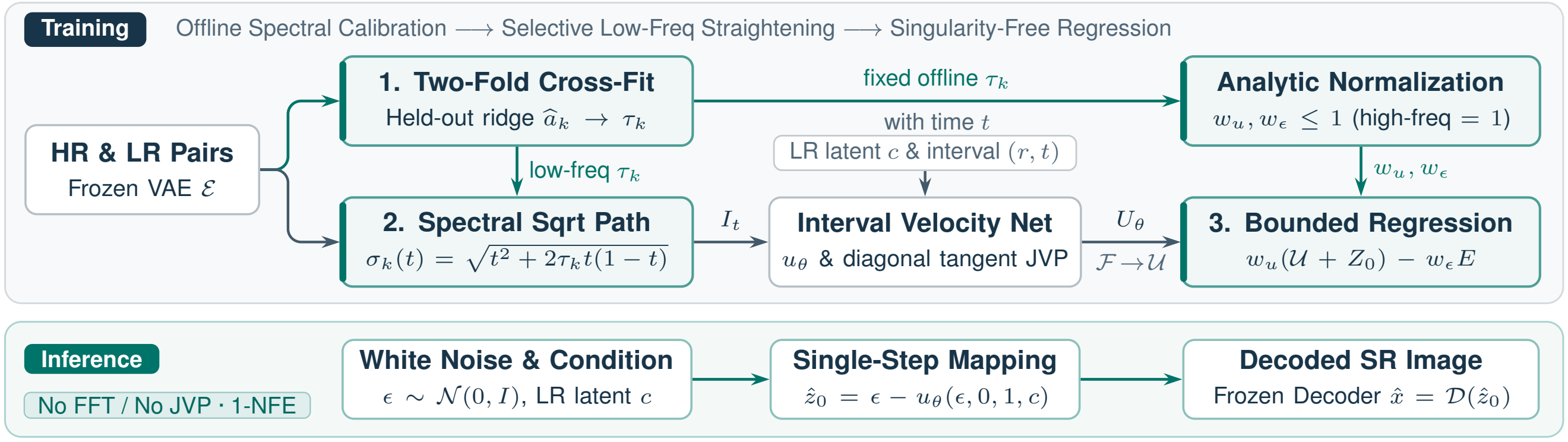

\subsection{Overview and conditional residual spectrum}
\label{sec:spectrum}

As shown in \cref{fig:pipeline}, \ours{} proceeds in three steps: (1) offline estimation of per-frequency LR prediction residual scales; (2) construction of a low-frequency straightening noise envelope preserving exact linear flow in high frequencies; and (3) singularity-free bounded mean-flow regression via clean-domain algebraic elimination and frequency-adaptive normalization. Inference uses a standard 1-NFE white-noise pass.

\lead{Two-fold cross-fitted conditional scale estimation}
With $Z_0=\F z_0$ and $C=\F c$ (\cref{sec:pre}), index $k$ jointly denotes spatial frequency and channel. Given condition $c$, define
\begin{equation}
 \mu_k(c)=\E[Z_{0,k}\mid c],\quad a_k^2(c)=\E[|Z_{0,k}-\mu_k(c)|^2\mid c].
 \label{eq:cond}
\end{equation}
Because SR datasets pair each LR image with a single HR truth, in-sample residuals would overfit and underestimate $a_k(c)$. We partition training images into two disjoint folds and fit complex ridge regression at each frequency $f$ on fold $F$:
\begin{equation}
 \min_{B_f,b_f}\ \frac{1}{|F|}\sum_{i\in F}
 \norm{Z_{0,if}-B_fC_{if}-b_f}_2^2+\gamma\norm{B_f}_{\mathrm F}^2.
 \label{eq:ridge}
\end{equation}
Each image's residual $e_{if}$ is evaluated by the predictor fitted on the \emph{opposite} fold. Pooling held-out residuals across all $N$ images in radial bin $\mathcal B$ and channel $j$ gives
\begin{equation}
 \widehat a_{j,\mathcal B}
 =\left(\frac{1}{N|\mathcal B|}\sum_{i=1}^{N}
       \sum_{f\in\mathcal B}|e_{if,j}|^2\right)^{1/2},
\end{equation}
linearly interpolated along radial frequency to obtain $\widehat a_k$. For any held-out predictor $m_k$, $\E[|Z_{0,k}-m_k(c)|^2\mid c]=a_k^2(c)+|\mu_k(c)-m_k(c)|^2\ge a_k^2(c)$, so $\widehat a_k$ includes mean-approximation bias and tends to slightly exceed $a_k$, motivating conservative shrinkage $\lambda\in(0,1)$.

\lead{Selective low-pass frequency schedule}
Denoting radial frequency in cycles/latent pixel by $\rho_k$, we define a smooth low-pass window $M_k$ and fixed path parameter $\tau_k$:
\begin{equation}
 \begin{aligned}
 M_k&=\exp[-(\rho_k/\rho_c)^p],\\
 \tau_k&=\mathbf 1_{\{M_k\geq\delta\}}M_k\operatorname{clip}(\lambda\widehat a_k,\tau_{\min},\tau_{\max}).
 \end{aligned}
 \label{eq:window}
\end{equation}
High frequencies with $M_k<\delta$ get $\tau_k=0$ identically. Radial sharing enforces conjugate symmetry, guaranteeing real inverse FFTs; $\tau_k$ is calibrated once offline and frozen during training.

\subsection{Deriving the spectral noise path from scale mismatch}
\label{sec:path}

Fixing $c$, consider one scalar coordinate in a real orthonormal basis where clean $X$ has mean $\mu$ and standard deviation $a>0$, independent of $E\sim\mathcal N(0,1)$.

\lead{Unknown means lock the signal schedule to $1-t$}
For an affine interpolant $I_t=\alpha(t)X+\beta(t)+\sigma(t)E$, transporting two distinct unknown conditional means $\mu_1\neq\mu_2$ linearly to zero without knowing $\mu$ requires $\alpha(t)\mu_i+\beta(t)=(1-t)\mu_i$ ($i=1,2$). Subtracting the two equations yields $\alpha(t)=1-t$ and $\beta(t)=0$ (Appendix~\appref{app:mean}{A}). Thus $I_t=(1-t)X+\sigma(t)E$, with marginal standard deviation
\begin{equation}
 s(t)=\sqrt{a^2(1-t)^2+\sigma^2(t)}.
 \label{eq:scale}
\end{equation}

\lead{Unique nonnegative square-root noise envelope}
For Gaussian $X\mid c\sim\mathcal N(\mu,a^2)$, the marginal ODE characteristic is $z_t=(1-t)\mu+s(t)\xi$ with $\ddot z_t=s''(t)\xi$ ($\xi=z_1$, Appendix~\appref{app:mean}{A}). Since $(1-t)\mu$ already moves at constant speed $-\mu$, curvature is controlled \textbf{solely by $s''(t)$}. Under linear noise $\sigma(t)=t$, $s_0(t)=\sqrt{a^2(1-t)^2+t^2}$ bends sharply near $t=0$ with $s_0''(0)=1/a$ whenever $a\ll 1$. Requiring linear scale evolution $s_\star(t)=(1-t)a+t$ and squaring \cref{eq:scale} gives $a^2(1-t)^2+\sigma^2(t)=a^2(1-t)^2+2at(1-t)+t^2$; the $a^2(1-t)^2$ terms cancel identically, uniquely yielding $\sigma(t)=\sqrt{t^2+2at(1-t)}$. Replacing unknown $a$ with calibrated $\tau_k$ gives our spectral training path:
\begin{equation}
 \boxed{\begin{aligned}
 \sigma_k(t)&=\sqrt{t^2+2\tau_k t(1-t)},\\
 I_t&=(1-t)z_0+\F^{-1}\!\left(\sigma(t)\odot\F\epsilon\right).
 \end{aligned}}
 \label{eq:path}
\end{equation}
Added variance $2\tau_k t(1-t)$ vanishes at $t\in\{0,1\}$ (preserving unit white noise at $t=1$), $\tau_k=0$ recovers exact linear interpolation in high frequencies, and $\sigma_k(t)\ge t$ prevents low-noise leakage.

\lead{Safe straightening under spectral mismatch}
Differentiating $s_\tau(t)=\sqrt{a^2(1-t)^2+t^2+2\tau t(1-t)}$ twice gives (Appendix~\appref{app:mean}{A})
\begin{equation}
 s_\tau''(t)=\frac{a^2-\tau^2}{s_\tau(t)^3},
 \qquad
 \frac{|s_\tau''(0)|}{s_0''(0)}=\left|1-(\tau/a)^2\right|.
 \label{eq:mismatch}
\end{equation}
At $\tau=a$, acceleration vanishes identically. Since $s_\tau\ge s_0$, any $\tau\in(0,\sqrt{2}a)$ satisfies $|1-(\tau/a)^2|<1$ and strictly lowers $|s_\tau''(t)|$ at \textbf{every} $t\in[0,1]$, whereas overestimating beyond $\sqrt{2}a$ worsens clean-end acceleration---explaining why conservative $\lambda<1$ guards against upward bias in $\widehat a_k$.

\lead{Closed-form MeanFlow interval correction}
Writing $s_t=s_\tau(t)$ and $G_{rt}=a^2(1-r)(1-t)+rt+\tau(r+t-2rt)$, \cref{eq:acc} integrates in closed form (Appendix~\appref{app:mean}{A}):
\begin{equation}
 (t-r)D_tu=\left(s'_t-\frac{s_t-s_r}{t-r}\right)\xi
 =\frac{(a^2-\tau^2)(t-r)}{s_t(s_rs_t+G_{rt})}\,\xi.
 \label{eq:closed}
\end{equation}
For the full 1-NFE interval ($r=0,t=1$), \cref{eq:closed} simplifies to $(a-\tau)\xi$ with RMS $|a-\tau|$, directly tying $\tau\to a$ to smaller JVP corrections.

\subsection{Clean-end straightening and velocity label singularity}
\label{sec:singularity}

Differentiating \cref{eq:path} along a fixed pair $(X,E)$ for any straightened coordinate ($\tau>0$) yields
\begin{equation}
 V^{\rm pair}_t=-X+\dot\sigma(t)E,\quad
 \dot\sigma(t)=\frac{t+\tau(1-2t)}{\sqrt{t^2+2\tau t(1-t)}}\sim\sqrt{\frac{\tau}{2t}}.
 \label{eq:singular}
\end{equation}
Because $\sigma^2(t)$ carries a positive linear term $2\tau t$, $\sigma(t)\sim\sqrt{2\tau t}$ has a vertical tangent at $t=0$ and $\dot\sigma(t)$ blows up as $t^{-1/2}$. Even when $\tau=a$ yields a perfectly straight marginal flow, the samplewise label second moment diverges as $t\downarrow 0$. The theorem below shows this singularity is unavoidable.

\begin{theorem}[Endpoint acceleration vs.\ label singularity]\label{th:obstruction}
Let $X$ have finite conditional second moment and standard deviation $a>0$, independent of $E\sim\mathcal N(0,1)$. Assume $\sigma(0)=0$, $\sigma(t)\ge t$ on a right neighborhood of $0$, and $s(t)$ in \cref{eq:scale} is $C^2$ up to $0$. If $s''(0)<1/a$, then $g=s'(0)+a>0$, and as $t\downarrow 0$,
\begin{equation}
 \dot\sigma(t)\sim\sqrt{\frac{ag}{2t}},\qquad
 \E[|\dot I_t|^2\mid c]\sim\frac{ag}{2t}.
\end{equation}
\end{theorem}
\noindent
\textbf{Proof intuition.}\enspace Full proof is in Appendix~\appref{app:limits}{B}. For $q(t)=\sigma^2(t)=s^2(t)-a^2(1-t)^2$, $q'(0)=2a(s'(0)+a)=2ag\ge 0$. If $g=0$, $q(t)=as''(0)t^2+o(t^2)$ and the floor $q(t)\ge t^2$ force $s''(0)\ge 1/a$, contradicting $s''(0)<1/a$. Hence $q'(0)>0$ is forced and $\dot\sigma=q'/(2\sqrt{q})\sim\sqrt{ag/(2t)}$. Dropping $\sigma(t)\ge t$ allows non-singular paths like $\sigma(t)=t^2$ at the cost of near-zero intermediate noise (Appendix~\appref{app:limits}{B}). Within \cref{eq:path}, $\lim_{t\downarrow 0}t\,\E[|\dot I_t|^2\mid c]=\tau/2$; cutting clean-end acceleration to $\eta\in[0,1)$ of the linear baseline requires by \cref{eq:mismatch}
\begin{equation}
 \tau_{\min}^{\star}=a\sqrt{1-\eta},
 \label{eq:cost}
\end{equation}
confirming that stronger straightening inevitably increases the leading singularity coefficient $\tau/2$.

\subsection{Singularity-free mean-flow regression and 1-NFE inference}
\label{sec:regression}

To eliminate $\dot\sigma(t)$ without global nonlinear time reparameterization, we transform the residual in linear time $t\in[0,1]$ in two analytic steps.

\lead{Clean-domain elimination and bounded normalization}
Omitting index $k$, for $t>0$ define
\begin{equation}
 h=t+\tau(1-t),\quad q=\sigma^2,\quad
 c_z=\frac{t+\tau(1-2t)}{h},\quad c_u=\frac{q}{h}.
 \label{eq:cu}
\end{equation}
Since $c_z(1-t)+c_u\equiv 1$ and $c_u\dot\sigma\equiv c_z\sigma$, substituting $\sigma E=I_t-(1-t)X$ into $c_uV_t^{\rm pair}=-c_uX+(c_u\dot\sigma)E$ gives the exact clean-domain identity
\begin{equation}
 c_u V^{\rm pair}_t=c_z I_t-X,
 \label{eq:elim}
\end{equation}
equivalently $c_u(V_t^{\rm pair}+X)=c_z\sigma E$. As $t\downarrow 0$ ($\tau>0$), $c_u\to 0$ and $c_z\to 1$, replacing singular $\dot\sigma$ with smooth $c_z\sigma\sim\sqrt{2\tau t}\to 0$ without ever evaluating $0\times\infty$. Next, we normalize across $(\tau,t)$ via
\begin{equation}
 D=\sqrt{c_u^2+(\kappa\tau)^2},\qquad
 w_u=c_u/D,\qquad w_\epsilon=c_z\sigma/D.
 \label{eq:weights}
\end{equation}
For $\tau=0$ (high frequencies), we directly set $w_u=w_\epsilon=1$ (including $t=0$); for $\tau>0$, $D\ge\kappa\tau>0$ and both weights extend continuously to $0$ at $t=0$.

\lead{Interval objective and uniform coefficient bound}
Following iMF~\cite{imf}, the shared network $u_\theta(z,r,t,c)$ uses its diagonal prediction $\hat v=u_\theta(I_t,t,t,c)$ to form
\begin{equation}
 U_\theta=u_\theta(I_t,r,t,c)
 +(t-r)\sg\!\left[\partial_tu_\theta+J_z u_\theta\,\hat v\right].
 \label{eq:jvp}
\end{equation}
With $\mathcal U=\F U_\theta$, $E=\F\epsilon$, and $K$ total coordinates, our flow loss is
\begin{equation}
 \boxed{\begin{aligned}
 R_{\theta,k}&=w_{u,k}(\mathcal U_k+Z_{0,k})-w_{\epsilon,k}E_k,\\
 \mathcal L_{\rm flow}&=\E\!\left[\frac{1}{K}\sum_k |R_{\theta,k}|^2\right].
 \end{aligned}}
 \label{eq:loss}
\end{equation}
For all $t>0$ and any data distribution, \cref{eq:elim} yields $R_{\theta,k}\equiv w_{u,k}(\mathcal U_k-V^{\rm pair}_{t,k})$ samplewise without forming $V^{\rm pair}$. Whenever $\tau_k=0$, $R_{\theta,k}=\mathcal U_k-(E_k-Z_{0,k})$ is exactly equivalent to linear iMF; for $\tau_k>0$, the effective squared weight is $H_k=w_{u,k}^2$.

\begin{proposition}[Sharp uniform coefficient bound]\label{prop:bound}
If $\kappa\ge 1$, then $0\le w_u\le 1$ and $|w_\epsilon|\le 1$ for all $t\in[0,1]$ and $\tau\ge 0$. Among positive $\kappa$, $\kappa\ge 1$ is also necessary for this bound to hold uniformly over the family.
\end{proposition}
\begin{proof}
$0\le w_u\le 1$ is immediate from $0\le c_u\le D$. Using $h^2=q+\tau^2(1-t)^2$,
\begin{equation}
 (c_z\sigma)^2-c_u^2
 =\frac{q}{h^2}\left[\tau^2(1-2t)^2-2\tau t^2\right]\leq\tau^2,
 \label{eq:bound}
\end{equation}
so $\kappa\ge 1$ ensures $(c_z\sigma)^2\le c_u^2+(\kappa\tau)^2=D^2$, giving $|w_\epsilon|\le 1$. Conversely, letting $\tau\downarrow 0$ along $t=\tau^{3/4}$ yields $q/h^2\to 1$ and $t^2/\tau\to 0$, so the left-hand side divided by $\tau^2$ approaches $1$, proving necessity. The $\tau=0$ branch holds by definition.
\end{proof}
\noindent
Because $w_u>0$ is deterministic given $(I_t,c,t>0)$, unrestricted least squares preserves the exact conditional mean velocity; for shared finite networks, $H_k=w_{u,k}^2$ reweights coordinates, which we isolate via matched-weight controls in \cref{sec:abl}.

\begin{table*}[t]
\centering
\renewcommand{\thetable}{1}
\caption{\textbf{One-step $\times4$ SR reconstruction on DIV2K.} DiT trained for 3,000 updates, averaged over all 100 validation images (PSNR in dB). Across all tables, \best{red bold} denotes the best result and \nextbest{blue} the second best within each comparison (ties at displayed precision share color).}
\label{tab:main}
\small\setlength{\tabcolsep}{3pt}\renewcommand{\arraystretch}{1.10}
\begin{tabular*}{\linewidth}{@{\extracolsep{\fill}}lcccccccc@{}}
\toprule
Method & NFE & PSNR$\uparrow$ & SSIM$\uparrow$ & LPIPS$\downarrow$ & CLIPIQA$\uparrow$ & MUSIQ$\uparrow$ & MANIQA$\uparrow$ & NIQE$\downarrow$\\
\midrule
A\enspace Linear iMF & 1 & \nextbest{27.344} & \nextbest{0.7560} & \nextbest{0.3618} & \nextbest{0.3407} & \nextbest{27.785} & \best{0.3802} & \nextbest{5.924}\\
D\enspace \ours{} & 1 & \best{27.451} & \best{0.7569} & \best{0.3609} & \best{0.3593} & \best{27.904} & \best{0.3802} & \best{5.762}\\
\bottomrule
\end{tabular*}
\end{table*}

\begin{figure*}[t]
\centering
\includegraphics[width=.91\linewidth]{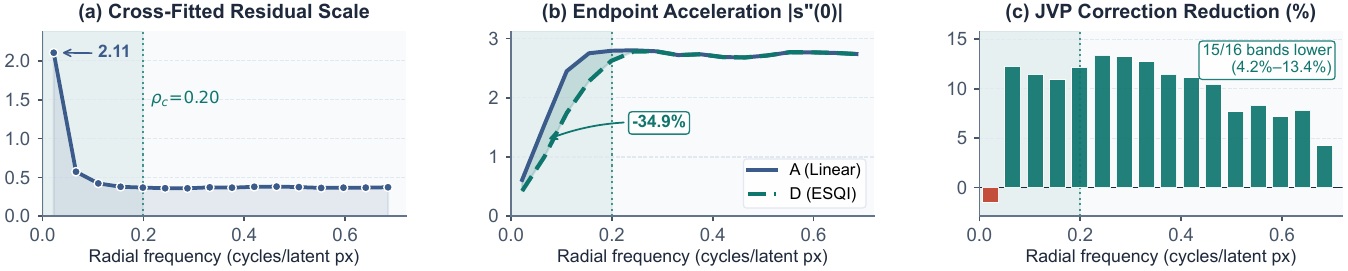}
\caption{\textbf{Conditional residual spectrum and JVP correction.} Shaded regions mark the low-pass window ($\rho\le\rho_c{=}0.20$). Left: two-fold residual scales. Middle: single-frequency clean-end $|s''(0)|$. Right: JVP correction RMS reduction vs.\ A across all 100 DIV2K validation crops.}
\label{fig:bands}
\end{figure*}

\lead{1-NFE inference and endpoint error decomposition}
At test time, one forward pass from $\epsilon\sim\mathcal N(0,I)$ produces the SR output without FFTs or JVPs:
\begin{equation}
 \hat z_0=\epsilon-u_\theta(\epsilon,0,1,c),\qquad \hat x=\mathcal D(\hat z_0).
 \label{eq:one}
\end{equation}
Defining $R_{\hat v}=u_\theta+t(\partial_tu_\theta+J_zu_\theta\hat v)-v$ along the true characteristic at $r=0$ and integrating over $[0,1]$ yields (Appendix~\appref{app:err}{C})
\begin{equation}
 \hat z_0-z_0=-\int_0^1 R_{\hat v}\,dt
 +\int_0^1 tJ_z u_\theta(\hat v-v)\,dt.
 \label{eq:end}
\end{equation}
The first integral captures $r=0$ interval self-consistency (Gap), while the second captures diagonal tangent error propagation, explaining why trajectory straightness $S$ and one-step Gap can diverge across backbones or cutoffs.

\section{Experiments}
\label{sec:experiments}

\subsection{Experimental setup}
\label{sec:setup}

We calibrate residual spectra and train on the 800 DIV2K~\cite{div2k} training images, evaluating one-step SR and trajectory dynamics on all 100 official validation images (0801--0900) under $\times4$ anti-aliased bicubic downsampling. Each batch takes 12 aligned crops ($256\times256$ HR / $64\times64$ LR); the VAE is frozen while all generator parameters update under AdamW (lr $5\times10^{-5}$, grad clip 5). The default backbone is a 12-layer DiT~\cite{dit} (width 768, 12 heads). Within each backbone, all compared groups share initialization, crops, time pairs, and noise, with 3 diagonal ($r=t$) samples per batch. Calibration uses 16 radial bands ($\gamma=10^{-4}$), with default $\lambda=0.6$, $\rho_c=0.20$, $p=4$, $\delta=0.01$, $\kappa=1.5$, and clip $[0.015,0.95]$. Decoding $\tilde x=\mathcal D(I_t-tu_\theta(I_t,0,t,c))$ applies identical pixel and VGG~\cite{vgg} supervision across groups:
\begin{equation}
 \mathcal L_{\rm train}=\mathcal L_{\rm flow}
 +0.5\,\mathcal L_1(\tilde x,x)+0.1\,\mathcal L_{\rm VGG}(\tilde x,x).
 \label{eq:train}
\end{equation}
Dynamics are evaluated at 1,000 updates and image quality at 3,000 updates; 95\% CIs use 10,000 paired bootstrap resamples over the 100 images.

\begin{figure*}[t]
\centering
\includegraphics[width=.79\linewidth]{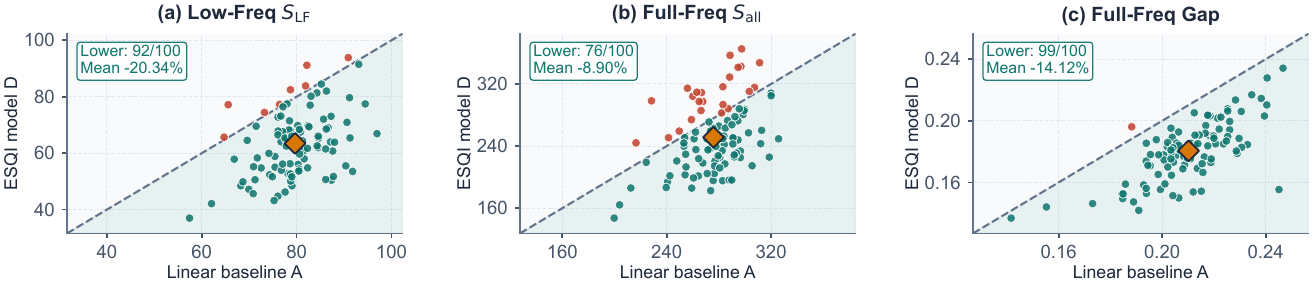}
\caption{\textbf{Per-image paired comparison on DiT (100 DIV2K images).} Baseline A vs.\ ESQI D; shaded region and teal dots favor D, gold diamonds show paired means.}
\label{fig:ode}
\end{figure*}

\begin{figure*}[t]
\centering
\includegraphics[width=.79\linewidth]{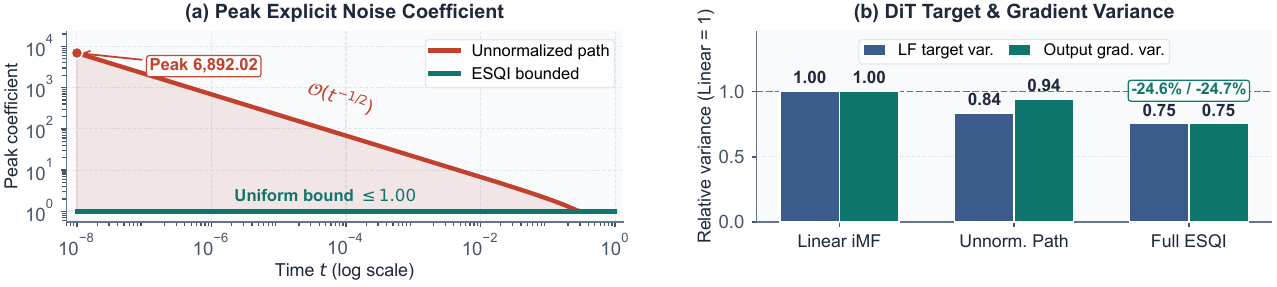}
\caption{\textbf{Explicit noise coefficient peak and supervision variance.} Left: peak explicit coefficient on a 129-point log grid. Right: relative low-frequency target and gradient variance on fixed DiT weights (32 noise draws, linear iMF $=1$).}
\label{fig:stability}
\end{figure*}

\subsection{One-step image reconstruction}
\label{sec:recon}

\Cref{tab:main} compares linear iMF (A) and full ESQI (D) at 3,000 updates with shared tile noise and stitching. We measure 4-pixel-shaved Y-channel PSNR/SSIM~\cite{ssim}, unshaved RGB LPIPS~\cite{lpips}, and no-reference CLIPIQA~\cite{clip}, MUSIQ~\cite{musiq}, MANIQA~\cite{maniqa}, and NIQE~\cite{niqe}. Across all 100 images, D improves PSNR on 89 images by $+0.107$ dB (95\% CI $[0.041,0.179]$ dB), raises SSIM ($+0.00082$) and CLIPIQA ($+0.0186$), and lowers NIQE ($-0.162$), with paired LPIPS $-0.00086$ (CI $[-0.00483,0.00382]$). Splitting shaved Y-channel error in Fourier space at $|f_x|,|f_y|\le 1/8$ cycles/pixel (peak 255), D raises LF-PSNR from 32.671 to 33.042 dB (+0.371 dB, 92/100 improved) while HF-PSNR shifts slightly from 29.032 to 29.004 dB (19/100 improved), confirming coarse-structure gains.

\subsection{Spectrum, trajectory dynamics, and stability}
\label{sec:dynamics}

\lead{Conditional spectrum and JVP correction}
In \cref{fig:bands}, held-out residual RMS peaks at 2.106 in the lowest band and clusters at 0.36--0.38 in mid-to-high bands, predicting up to 34.94\% clean-end acceleration reduction around $\rho\approx 0.066$ (\cref{eq:mismatch}). Across all 100 validation center crops, D lowers empirical JVP correction RMS (\cref{eq:jvp}) on 15/16 bands by 4.23\%--13.42\% (with $+1.50\%$ in the lowest band $\rho=0.022$), including $\tau_k=0$ bands via shared representations.

\lead{Trajectory straightness and one-step consistency}
On all 100 validation center crops with fixed initial noise $z_1$, we integrate $\hat v$ from $t=1$ to $0$ via 40-step RK4 to endpoint $z_0$ and compute Rectified Flow~\cite{rf} straightness ($d=z_1-z_0$, $1{:}2{:}2{:}1$ stage weights):
\begin{equation}
 S_P=\int_0^1 \E\big[\norm{P(\hat v(z_t,t,c)-d)}_2^2\big]\,dt.
 \label{eq:geo}
\end{equation}
$P=I$ gives $S_{\rm all}$ and orthogonal projection onto D's mask $\{\tau_k>0\}$ (1,108/4,096 coordinates, fixed across groups) gives $S_{\rm LF}$, which vanishes at $\tau=a$ in the scalar Gaussian model. One-step self-consistency is measured by $\mathrm{Gap}=\E[\norm{\hat z_0^{\rm 1NFE}-z_0}_2/\sqrt{4096}]$. In \cref{fig:ode,tab:traj}, DiT lowers $S_{\rm LF}$, $S_{\rm all}$, and Gap on 92, 76, and 99 of 100 images by 20.34\%, 8.90\%, and 14.12\%; low-frequency reduction ($16.20$) accounts for 65.97\% of the total $S_{\rm all}$ drop.

\begin{table}[t]
\centering
\renewcommand{\thetable}{2}
\caption{\textbf{Path and weight ablation (DiT, 1k updates, 100 images).} B, C, and D share D's weights $H_k$; bottom row uses unrounded means.}
\label{tab:traj}
\small\setlength{\tabcolsep}{3.5pt}\renewcommand{\arraystretch}{1.01}
\begin{tabular*}{\linewidth}{@{\extracolsep{\fill}}lccc@{}}
\toprule
Group & $S_{\rm LF}\!\downarrow$ & $S_{\rm all}\!\downarrow$ & Gap$\downarrow$\\
\midrule
A\enspace Linear baseline & 79.68 & 275.84 & 0.21018\\
B\enspace Reweight only & 89.28 & 313.96 & \nextbest{0.20429}\\
C\enspace Uniform scale & \best{63.04} & \best{251.18} & 0.20921\\
D\enspace Full ESQI & \nextbest{63.47} & \nextbest{251.27} & \best{0.18049}\\
\midrule
D vs.\ A drop & 20.34\% & 8.90\% & 14.12\%\\
\bottomrule
\end{tabular*}
\end{table}

\begin{table}[t]
\centering
\renewcommand{\thetable}{2a}
\caption{\textbf{Scheduled frequency band (100 images).} C--F share total added variance and use D's fixed mask for $S_{\rm LF}$.}
\label{tab:regions}
\small\setlength{\tabcolsep}{3.5pt}\renewcommand{\arraystretch}{1.01}
\begin{tabular*}{\linewidth}{@{\extracolsep{\fill}}lccc@{}}
\toprule
Band scope & $S_{\rm LF}\!\downarrow$ & $S_{\rm all}\!\downarrow$ & Gap$\downarrow$\\
\midrule
A\enspace Unscheduled & 79.68 & 275.84 & 0.21018\\
E\enspace High-freq only & 70.42 & \best{227.39} & 0.22757\\
C\enspace Low-freq uniform & \best{63.04} & 251.18 & \nextbest{0.20921}\\
F\enspace Full spectrum & 66.51 & \nextbest{229.13} & 0.22400\\
D\enspace Low-freq adaptive & \nextbest{63.47} & 251.27 & \best{0.18049}\\
\bottomrule
\end{tabular*}
\end{table}

\begin{table*}[t]
\centering
\renewcommand{\thetable}{3}
\caption{\textbf{Supervision stability under fixed model weights (32 noise draws).} Lower target and gradient variance is better.}
\label{tab:noise}
\small\setlength{\tabcolsep}{3pt}\renewcommand{\arraystretch}{1.00}
\begin{tabular*}{\linewidth}{@{\extracolsep{\fill}}lcccccc@{}}
\toprule
Backbone & Supervision Form & Coeff.\ Bound & FP32 Peak & Target Var.$\downarrow$ & Grad.\ Var.\ ($10^{-6}$)$\downarrow$ & Non-finite$\downarrow$\\
\midrule
DiT & Linear iMF & $1$ & \best{1.00} & 0.8632 & 9.799 & \best{0.0\%}\\
DiT & Straightened (unnorm.) & $\infty$ & \nextbest{6892.02} & \nextbest{0.7218} & \nextbest{9.208} & \best{0.0\%}\\
DiT & Full ESQI & $\leq 1$ & \best{1.00} & \best{0.6510} & \best{7.374} & \best{0.0\%}\\
\midrule
U-Net & Linear iMF & $1$ & \best{1.00} & 0.8989 & 3.084 & \best{0.0\%}\\
U-Net & Straightened (unnorm.) & $\infty$ & \nextbest{6892.02} & \nextbest{0.7551} & \nextbest{2.552} & \best{0.0\%}\\
U-Net & Full ESQI & $\leq 1$ & \best{1.00} & \best{0.6781} & \best{1.342} & \best{0.0\%}\\
\bottomrule
\end{tabular*}
\end{table*}

\lead{Analytic elimination and supervision stability}
Over $[10^{-8},1]$ (129 log points), unnormalized noise coefficients peak at 6,892.02 whereas \cref{eq:weights} bounds them at 1.00 (\cref{fig:stability}). FP32 analytic residuals match FP64 within $2.79\times10^{-6}$, remain finite at $t=0$, and show zero deviation in high frequencies. Across 32 noise draws on fixed checkpoint D, normalization cuts target and output-layer gradient variance by 9.80\% and 19.92\% vs.\ the unnormalized path, and by 24.58\% and 24.74\% vs.\ linear iMF (\cref{tab:noise}).

\subsection{Path and normalization ablations}
\label{sec:abl}

\lead{Weight vs.\ path decoupling and frequency allocation}
In \cref{tab:traj}, B applies D's weights $H_k=w_{u,k}^2$ to the linear path; C shares both $H_k$ and total added variance with D via uniform window scale $\tau_k^{\rm C}=\widetilde M_k\sum_j\tau_j/\sum_j\widetilde M_j$. Reweighting alone (A$\to$B) worsens $S_{\rm LF}$ (79.68$\to$89.28), whereas switching to our adaptive path under matched weights (B$\to$D) lowers $S_{\rm LF}$, $S_{\rm all}$, and Gap by 28.90\%, 19.97\%, and 11.65\% on 100/100 images. At equal total variance (C vs.\ D), straightness is nearly identical ($S_{\rm LF}$ $+0.68\%$, CI $[-0.66\%,2.02\%]$; $S_{\rm all}$ $+0.04\%$), yet D cuts Gap by 13.73\% on 100/100 images, showing that per-frequency calibration primarily benefits 1-NFE consistency.

\begin{figure}[t]
\centering
\includegraphics[width=\linewidth]{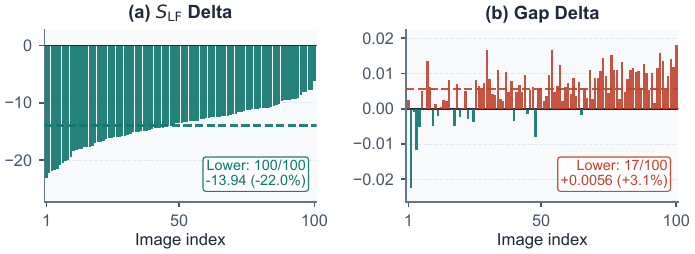}
\caption{\textbf{Cutoff enlargement ($\rho_c{=}0.30$ vs.\ $0.20$, 100 images).} Dashed lines show means; 100/100 lower $S_{\rm LF}$ vs.\ 17/100 for Gap.}
\label{fig:paired}
\end{figure}

\lead{Band scope and hyperparameter sweeps}
\Cref{tab:regions} compares D against high-frequency-only (E) and full-spectrum (F) schedules of equal parameter sum: D lowers $S_{\rm LF}$ by 9.87\% (E) and 4.57\% (F), and lowers Gap by 20.69\% and 19.42\% on 100/100 images. In \cref{tab:sweep}, $\lambda=0.6$ minimizes $S_{\rm all}$ and Gap ($\lambda=1.2$ cuts $S_{\rm LF}$ by 3.96\% but raises $S_{\rm all}$ by 5.37\% and Gap by 12.33\%). Lowering $\kappa$ from $1.5$ to $1.0$ trims $S_{\rm LF}$ ($-4.44\%$) but raises Gap by 16.28\% on 100/100 images, while $\kappa\in\{2.0,3.0\}$ raises Gap by 12.15\% and 20.55\%. Shrinking $\rho_c$ to $0.10$ hurts $S_{\rm LF}$ and Gap on 100/100 images ($S_{\rm all}$ on 98/100). Enlarging $\rho_c$ to $0.30$ cuts $S_{\rm LF}$ ($-21.96\%$) and $S_{\rm all}$ ($-15.34\%$) on all 100 images, yet \cref{fig:paired} shows Gap drops on only 17/100 images (+3.08\% mean, CI $[2.36\%,3.79\%]$), motivating $\rho_c=0.20$.

\begin{table}[t]
\centering
\renewcommand{\thetable}{2b}
\caption{\textbf{Single-factor ablations (100 images).} $\lambda{=}0.6$, $\kappa{=}1.5$, $\rho_c{=}0.20$ is default D.}
\label{tab:sweep}
\small\setlength{\tabcolsep}{3.5pt}\renewcommand{\arraystretch}{0.96}
\begin{tabular*}{\linewidth}{@{\extracolsep{\fill}}lccc@{}}
\toprule
Parameter & $S_{\rm LF}\!\downarrow$ & $S_{\rm all}\!\downarrow$ & Gap$\downarrow$\\
\midrule
$\lambda = 0.3$ & 86.80 & 301.63 & 0.25613\\
$\lambda = 0.6$ & \nextbest{63.47} & \best{251.27} & \best{0.18049}\\
$\lambda = 0.9$ & 63.61 & 270.60 & 0.21201\\
$\lambda = 1.2$ & \best{60.96} & \nextbest{264.76} & \nextbest{0.20275}\\
\midrule
$\kappa = 1.0$ & \best{60.66} & \best{250.67} & 0.20988\\
$\kappa = 1.5$ & \nextbest{63.47} & \nextbest{251.27} & \best{0.18049}\\
$\kappa = 2.0$ & 68.18 & 261.35 & \nextbest{0.20242}\\
$\kappa = 3.0$ & 76.82 & 284.57 & 0.21758\\
\midrule
$\rho_c = 0.10$ & 88.92 & 322.07 & 0.21622\\
$\rho_c = 0.20$ & \nextbest{63.47} & \nextbest{251.27} & \best{0.18049}\\
$\rho_c = 0.30$ & \best{49.54} & \best{212.73} & \nextbest{0.18605}\\
\bottomrule
\end{tabular*}
\end{table}

\begin{table}[t]
\centering
\renewcommand{\thetable}{2c}
\caption{\textbf{Cross-backbone validation (1k updates, 100 images).} Paired linear iMF (A) vs.\ ESQI (D) within each backbone.}
\label{tab:back}
\small\setlength{\tabcolsep}{3.5pt}\renewcommand{\arraystretch}{1.01}
\begin{tabular*}{\linewidth}{@{\extracolsep{\fill}}lccc@{}}
\toprule
Backbone \& Method & $S_{\rm LF}\!\downarrow$ & $S_{\rm all}\!\downarrow$ & Gap$\downarrow$\\
\midrule
DiT\enspace A & \nextbest{79.68} & \nextbest{275.84} & \nextbest{0.21018}\\
DiT\enspace D & \best{63.47} & \best{251.27} & \best{0.18049}\\
\midrule
U-Net\enspace A & \nextbest{78.38} & \best{239.26} & \best{0.21400}\\
U-Net\enspace D & \best{59.12} & \nextbest{269.63} & \nextbest{0.24460}\\
\bottomrule
\end{tabular*}
\end{table}

\subsection{Cross-backbone validation}
\label{sec:backbones}

In \cref{tab:back}, ESQI lowers U-Net~\cite{unet} $S_{\rm LF}$ from 78.38 to 59.12 ($-24.58\%$, 94/100 improved), confirming consistent low-frequency straightening across backbones, while U-Net $S_{\rm all}$ rises from 239.26 to 269.63 ($-19.26$ low-freq offset by $+49.63$ elsewhere) and Gap rises $+14.30\%$ (7/100 improved), reflecting the distinct terms in \cref{eq:end}. In \cref{tab:noise}, ESQI cuts target/gradient variance by 24.58\%/24.74\% (DiT) and 24.56\%/56.48\% (U-Net) vs.\ linear iMF (and 10.19\%/47.41\% on U-Net vs.\ unnormalized). At 3,000 updates on DiT, Gap is 0.3535 (A) vs.\ 0.5199 (D) despite D's $+0.107$ dB PSNR gain against ground truth, reflecting different reference endpoints.

\section{Limitations and conclusion}
\label{sec:conclusion}

\lead{Limitations}
\ours{} concentrates its gains on the LR-constrained low-frequency subspace without targeted high-frequency texture enhancement. On DIV2K $\times4$, PSNR improvement stems mainly from low frequencies (LF-PSNR $+0.371$ dB), while high frequencies keep the linear path with a slight HF-PSNR dip ($-0.028$ dB). High frequencies carry large conditional uncertainty and mild scale mismatch, limiting leverage from marginal scale straightening; \cref{tab:regions,tab:back} also show that extending the schedule to high frequencies or local U-Net backbones can hurt one-step consistency. Combining our low-frequency framework with high-frequency perceptual guidance or cross-scale modulation is left for future work.

\lead{Conclusion}
We proposed \ours{}, calibrating per-frequency residual scales via two-fold cross-fitting to build a selective low-frequency square-root noise envelope and resolving the clean-end singularity via clean-domain elimination and bounded normalization ($\le 1$). Across all 100 DIV2K validation images (1,000 updates), \ours{} cuts $S_{\rm LF}$ by 20.34\% (DiT) and 24.58\% (U-Net) while improving DiT full-frequency straightness and consistency; at 3,000 updates, DiT gains $+0.107$ dB PSNR driven mainly by low-frequency fidelity under a standard 1-NFE interface.

\clearpage
\maketitlesupplementary
\appendix
\section{Signal schedule and Gaussian characteristics}
\label{app:mean}

\lead{Affine transport of unknown conditional means}
Fix time $t$ and consider $I_t=\alpha(t)X+\beta(t)+\sigma(t)E$. Requiring the same coefficients $(\alpha,\beta)$ to transport two distinct possible conditional means $\mu_1\neq\mu_2$ linearly to $(1-t)\mu_i$ yields $\alpha\mu_i+\beta=(1-t)\mu_i$ for $i=1,2$. Subtracting the two identities gives $\alpha=1-t$ and hence $\beta=0$. This uniqueness applies to the affine family excluding explicit corrections dependent on the unknown conditional mean.

\lead{Alternative factorization when the mean is known}
Let $s_\star(t)=(1-t)a+t$ and $\theta(t)=\pi t/2$. If the true conditional mean $\mu$ were known, one could decompose the interpolant as
\begin{equation}
 \begin{aligned}
 I_t&=(1-t)\mu+\frac{s_\star(t)}{a}\cos\theta(t)(X-\mu)\\
 &\quad+s_\star(t)\sin\theta(t)E.
 \end{aligned}
\end{equation}
Its marginal standard deviation remains linear while all coefficient derivatives remain finite for fixed $a>0$. However, substituting an estimate $m$ for $\mu$ shifts the conditional mean away from $(1-t)\mu$ by
\[
 \left[\frac{s_\star(t)}{a}\cos\theta(t)-(1-t)\right](\mu-m).
\]
At any fixed interior time, the error amplification factor grows as $\mathcal{O}(1/a)$ as $a\to 0$. This clarifies the distinction between variance paths and factorizations studied by Claustre~\etal~\maincite{gauss}, and underscores why the fixed signal schedule $1-t$ is essential to Theorem~\mainref{th:obstruction}.

\lead{Scalar ODE derivation}
Given $c$, let $X\sim\mathcal N(\mu,a^2)$ independent of $E\sim\mathcal N(0,1)$ and write $m_t=(1-t)\mu$. Joint Gaussianity and $\operatorname{Cov}(\dot I_t,I_t)=s(t)s'(t)$ yield
\[
 v(z,t,c)=-\mu+\frac{s'(t)}{s(t)}(z-m_t).
\]
Thus $(z_t-m_t)/s(t)$ is invariant along characteristics and equals $\xi=z_1$ at $t=1$, giving $z_t=m_t+s(t)\xi$. In multi-frequency systems with conditionally independent Gaussian coordinates, this exact solution applies coordinatewise.

\lead{Mismatch sensitivity}
Writing the marginal variance of \maineq{eq:path} as $s_\tau^2=At^2+2Bt+C$ with $A=1+a^2-2\tau$, $B=\tau-a^2$, and $C=a^2$, direct differentiation gives $s_\tau''=(AC-B^2)/s_\tau^3=(a^2-\tau^2)/s_\tau^3$. Within this path family, $\lim_{t\downarrow 0}t\,\E[|V_t^{\rm pair}|^2\mid c]=\tau/2$. Enforcing $|1-(\tau/a)^2|\le\eta$ for $\eta\in[0,1]$ is equivalent to $a\sqrt{1-\eta}\le\tau\le a\sqrt{1+\eta}$, whose lower endpoint minimizes the leading singularity coefficient.

\lead{Closed-form interval correction}
With $s_t^2=At^2+2Bt+C$ and $G_{rt}=Art+B(r+t)+C$, direct expansion verifies
\[
 \begin{aligned}
 (t-r)s_t s'_t&=s_t^2-G_{rt},\\
 s_r^2 s_t^2-G_{rt}^2&=(AC-B^2)(t-r)^2.
 \end{aligned}
\]
Subtracting $s_t(s_t-s_r)$ from the first identity gives $s_rs_t-G_{rt}$, and rationalizing with the second (using $s_r,s_t>0,G_{rt}\ge 0$) and $AC-B^2=a^2-\tau^2$ proves \maineq{eq:closed}. For $r=0,t=1$, $G_{01}=\tau$, so the full-interval correction RMS for $\xi\sim\mathcal N(0,1)$ is exactly $|a-\tau|$.

\lead{Conditional variance of velocity labels}
In the same Gaussian model, the linear map $(X,E)\mapsto(I_t,\dot I_t)$ has determinant $\sigma+(1-t)\dot\sigma$, so the conditional variance of $\dot I_t$ given $(I_t,c)$ at $t>0$ is
\[
 \operatorname{Var}(\dot I_t\mid I_t,c)
 =\frac{a^2[\sigma+(1-t)\dot\sigma]^2}{s_\tau(t)^2}
 =\frac{a^2 h^2}{s_\tau(t)^2 q}.
\]
For fixed $\tau>0$, this diverges as $\tau/(2t)$. Scaling the label by $w_u$ transforms the conditional variance into $a^2 q/(s_\tau^2 D^2)$, which vanishes smoothly as $t\downarrow 0$. Whereas this analyzes fixed state $I_t$, Table~\mainref{tab:noise} fixes image crops and resamples noise to measure empirical training fluctuation.

\section{Boundary conditions of the obstruction theorem}
\label{app:limits}

\lead{Proof of Theorem~\mainref{th:obstruction}}
Let $q(t)=s(t)^2-a^2(1-t)^2=\sigma^2(t)$. Then $q(0)=0$ and $q'(0)=2ag\ge 0$. If $g=0$, then $q''(0)=2as''(0)$, so $q(t)=as''(0)t^2+o(t^2)$. The local floor $q(t)\ge t^2$ then implies $s''(0)\ge 1/a$, contradicting $s''(0)<1/a$. Hence $q'(0)>0$, and $\dot\sigma=q'/(2\sqrt{q})$ gives the first asymptotic. By independence, $\E[|\dot I_t|^2\mid c]=\E[X^2\mid c]+\dot\sigma^2$, yielding the second asymptotic.\hfill$\square$

\lead{Dropping the local noise floor}
Setting $\sigma(t)=t^2$ produces bounded samplewise derivatives and $s(t)=a(1-t)+\mathcal{O}(t^4)$, so $s''(0)=0$. Removing $\sigma(t)\ge t$ thus invalidates the obstruction at the expense of vanishing intermediate noise near clean data.

\lead{Clean-end acceleration vs.\ global straightness}
For $b\ge 0$, define $\sigma_b(t)=t+bt^2(1-t)$ and $s_b^2=a^2(1-t)^2+\sigma_b^2$. This schedule has bounded slope on $[0,1]$, preserves endpoints, and fixes $s_b''(0)=1/a$. Letting $J(b)=\int_0^1[s_b'(t)-(1-a)]^2\,dt$, since $\partial_b s_b|_0=t^3(1-t)/s_0(t)$ vanishes at $0$ and $1$, integration by parts gives
\begin{equation}
 J'(0)=-2\int_0^1 s_0''(t)\frac{t^3(1-t)}{s_0(t)}\,dt<0.
\end{equation}
Small positive $b$ preserves clean-end acceleration while still lowering global velocity variation.

\lead{Non-uniform time sampling}
For any straightened coordinate, the unnormalized label second moment diverges as $\tau/(2t)$, so any time density bounded below near $0$ yields an infinite time-averaged second moment. Under logit-normal sampling $T=(1+\exp(-G))^{-1}$ with Gaussian $G$, $\E[1/T]=1+\E[\exp(-G)]<\infty$, and ordered pairs satisfy $1/\min(T_1,T_2)\le 1/T_1+1/T_2$, giving a finite expectation despite unbounded pointwise peaks.

\section{Endpoint error decomposition for 1-NFE mapping}
\label{app:err}

Integrating by parts over $[r,t]$ yields $\int_r^t(s-r)\ddot z_s\,ds=(t-r)\dot z_t-(z_t-z_r)$, proving \maineq{eq:acc}. Fixing $r=0$ along the exact characteristic and defining
\[
 R_{\hat v}=u_\theta+t(\partial_tu_\theta+J_zu_\theta\hat v)-v,
\]
assuming integrability and $\lim_{t\downarrow 0}t\,u_\theta(z_t,0,t,c)=0$, differentiating $t\,u_\theta(z_t,0,t,c)$ along the true flow yields $v+R_{\hat v}+tJ_zu_\theta(v-\hat v)$. Combining with \maineq{eq:one} gives
\begin{equation}
 \hat z_0-z_0=-\int_0^1 R_{\hat v}\,dt
 +\int_0^1 tJ_zu_\theta(\hat v-v)\,dt.
\end{equation}
The first integral captures the $r=0$ consistency residual and the second captures diagonal tangent error propagation. For Gap in Table~\mainref{tab:traj}, integrating along the model's own diagonal field $\hat v$ (characteristic $\tilde z_t$) with $\widetilde R=u_\theta+t(\partial_tu_\theta+J_zu_\theta\hat v)-\hat v$ similarly gives
\[
 \hat z_0-\tilde z_0=-\int_0^1 \widetilde R(\tilde z_t,0,t,c)\,dt.
\]
Up to RK4 discretization error, Gap measures the RMS of this self-consistency integral, whereas $S_P$ measures squared deviation of projected instantaneous velocity from endpoint displacement.

\section{Training procedure and bootstrap intervals}
\label{app:details}

\begin{center}
\begin{minipage}{.96\linewidth}
\hrule\smallskip
\textbf{Training update}\quad Single optimization step after offline calibration
\begin{enumerate}[label=\arabic*.,leftmargin=1.5em,itemsep=1pt,topsep=2pt]
\item Encode aligned HR/LR crops, sample white noise $\epsilon$ and interval $0\le r\le t\le 1$.
\item Construct $I_t$ via unitary 2D-FFT and fixed $\tau$ using \maineq{eq:path}; take the linear branch whenever $\tau_k=0$ before dividing in \maineq{eq:cu}.
\item Predict diagonal tangent $\hat v$, evaluate $u_\theta$ and its JVP at fixed $(r,c)$, stop gradients on the correction in \maineq{eq:jvp}, and transform to Fourier space.
\item Compute the bounded flow loss \maineq{eq:loss}, add auxiliary image supervision \maineq{eq:train}, and update generator weights.
\end{enumerate}
\smallskip\hrule
\end{minipage}
\end{center}

\lead{Paired differences and confidence intervals}
Table~S1 reports mean paired reconstruction differences across all 100 DIV2K validation images (0801--0900). Table~S2 evaluates trajectory metrics on the exact same 100 validation images with fixed center crops and initial noise, computing relative percentage change $100(\bar m_{\rm new}/\bar m_{\rm base}-1)$. Both tables compute 95\% confidence intervals from the 2.5th and 97.5th percentiles of 10,000 paired bootstrap resamples over validation image indices, capturing cross-image variation for fixed checkpoints.

\begin{center}\begin{minipage}{\linewidth}
\small
\textbf{Table S1.\quad Paired DiT reconstruction differences (3,000 updates, 100 images).}\par\smallskip
\setlength{\tabcolsep}{2pt}
\begin{tabular*}{\linewidth}{@{\extracolsep{\fill}}lrrr@{}}\toprule
Metric & D $-$ A & 95\% CI & Improved\\
\midrule
PSNR (dB) & $0.107$ & $[0.041,0.179]$ & 89\\
SSIM & $0.00082$ & $[0.00031,0.00134]$ & 64\\
LPIPS & $-0.00086$ & $[-0.00483,0.00382]$ & 62\\
CLIPIQA & $0.01863$ & $[0.01399,0.02341]$ & 81\\
MUSIQ & $0.120$ & $[-0.039,0.277]$ & 59\\
MANIQA & $-0.00001$ & $[-0.00160,0.00158]$ & 55\\
NIQE & $-0.162$ & $[-0.189,-0.136]$ & 92\\
LF-PSNR (dB) & $0.371$ & $[0.233,0.515]$ & 92\\
HF-PSNR (dB) & $-0.028$ & $[-0.038,-0.019]$ & 19\\
\bottomrule\end{tabular*}
\smallskip
Improved counts follow each metric's preferred direction out of 100 images.
\end{minipage}\end{center}

\begin{center}\begin{minipage}{\linewidth}
\small
\textbf{Table S2.\quad Relative trajectory and consistency changes (1,000 updates, 100 images).}\par\smallskip
\setlength{\tabcolsep}{2pt}
\begin{tabular*}{\linewidth}{@{\extracolsep{\fill}}llrrr@{}}\toprule
Baseline & Metric & $\Delta$ (\%) & 95\% CI (\%) & Improved\\
\midrule
A & $S_{\rm LF}$ & $-20.34$ & $[-22.83,-17.80]$ & 92\\
 & $S_{\rm all}$ & $-8.90$ & $[-11.71,-6.09]$ & 76\\
 & Gap & $-14.12$ & $[-15.42,-12.88]$ & 99\\
\midrule
B & $S_{\rm LF}$ & $-28.90$ & $[-29.63,-28.15]$ & 100\\
 & $S_{\rm all}$ & $-19.97$ & $[-20.70,-19.19]$ & 100\\
 & Gap & $-11.65$ & $[-12.31,-10.99]$ & 100\\
\midrule
C & $S_{\rm LF}$ & $0.68$ & $[-0.66,2.02]$ & 51\\
 & $S_{\rm all}$ & $0.04$ & $[-0.97,1.09]$ & 63\\
 & Gap & $-13.73$ & $[-14.40,-13.06]$ & 100\\
\midrule
U-Net & $S_{\rm LF}$ & $-24.58$ & $[-26.84,-22.19]$ & 94\\
 & $S_{\rm all}$ & $12.69$ & $[11.01,14.50]$ & 3\\
 & Gap & $14.30$ & $[12.26,16.39]$ & 7\\
\bottomrule\end{tabular*}\par\smallskip
First three blocks compare DiT D against A, B, and C; bottom block compares U-Net D against U-Net A. Negative $\Delta$ indicates improvement; counts are out of 100 images.
\end{minipage}\end{center}

\end{document}